\documentclass[letterpaper]{article}
\usepackage[preprint]{aaai2027}
\usepackage[hyphens]{url}
\usepackage{graphicx}
\usepackage{natbib}
\usepackage{caption}
\usepackage{booktabs}
\usepackage{amsmath}
\usepackage{amssymb}
\usepackage{multirow}

\title{If You Catch My Drift: Understanding Temporal Shift in Neural Risk Prediction}
\author{
    Maxmillan Ries, Karthik Mohan, Bruce Guthrie, Sohan Seth
}
\affiliations{
    University of Edinburgh
}

\usepackage{tikz}

\newcommand{\circleletter}[2][blue!25]{%
  \tikz[baseline=-0.75ex]{%
    \node[
      circle,
      fill=#1,
      text=black,
      font=\scshape,
      inner sep=1pt,
      minimum size=2ex
    ] (char) {#2};%
  }%
}

\newcommand{\nAPC}{{\texttt{nAPC}}}
\newcommand{{\nAPCr}}{{\nAPC\kern0.05em\circleletter{r}}}
\newcommand{{\nAPCa}}{{\nAPC\kern0.05em\circleletter{a}}}
\newcommand{{\nAPCh}}{{\nAPC\kern0.05em\circleletter{h}}}
\newcommand{\nAPCrah}{\nAPC\kern0.05em\circleletter{r}\kern0.05em\circleletter{a}\kern0.05em\circleletter{h}}

\begin{document}

\maketitle

\begin{abstract}
Longitudinal health records increasingly span changes in patient populations, clinical practice, measurement, and coding. This temporal drift can occur within the histories used for model training, so treating it only as a shift between training and test data misses an important source of heterogeneity. We use age, period, and cohort coordinates to condition three stages of continuous-time neural multi-state risk models: the representation of recorded events, interaction with prior history, and transition-intensity output. These routes encode different assumptions about whether temporal variation changes the meaning of recorded events, the relevance of prior history, or the current transition process. This distinction matters because similarly accurate models can imply different temporal patterns of clinical risk, so predictive performance alone cannot justify interpreting their fitted calendar effects. Across known-truth simulations and temporally ordered evaluations in HRS, SHARE, and the SAIL Databank, calendar conditioning can improve forecasting and calibration, with benefits varying by route and evaluation target, while simulations show that predictive accuracy and faithful temporal recovery need not favour the same model. Our results support treating calendar context as an explicit modelling choice, selecting its insertion point through temporally ordered validation, and assessing forecasting and temporal interpretation separately.
\end{abstract}

\section{Introduction}

The growing availability of electronic health records (EHRs) has
expanded neural clinical prediction
\citep{carrasco2023longitudinal}. Unlike fixed-period cohorts,
longitudinal EHRs may span changes in patient populations,
measurement, coding, treatment, and clinical policy
\citep{subbaswamy2020shift}. Temporal-drift studies typically train in
one period and evaluate in a later one, using recalibration,
reweighting, fine-tuning, or transfer learning to adapt to the target
environment
\citep{guo2022temporalshift,guo2023foundation,lee2023stable}.

This framing treats the training data as a coherent source environment,
although temporal heterogeneity may already be embedded within
longitudinal histories. Both sides of a prediction can drift: calendar
time may change the meaning of recorded events and the outcome process
at the forecast date. For example, treatment advances can alter the
prognosis associated with a diagnosis, while changing access,
screening, and coding practices can alter the meaning of its presence
or absence
\citep{agniel2018biases,nestor2019feature,subbaswamy2020shift}. A sequence encoder may exploit these associations but, without explicit calendar coordinates, cannot represent elapsed time, calendar environment, and birth-cohort context as distinct modelling inputs. We therefore ask not
only whether calendar context should be included, but where it should
enter: the representation of recorded events, interaction with prior
history, or the transition process at the forecast date.

\begin{figure}[t]
\centering
\includegraphics[width=\columnwidth,height=0.507898516036\columnwidth]{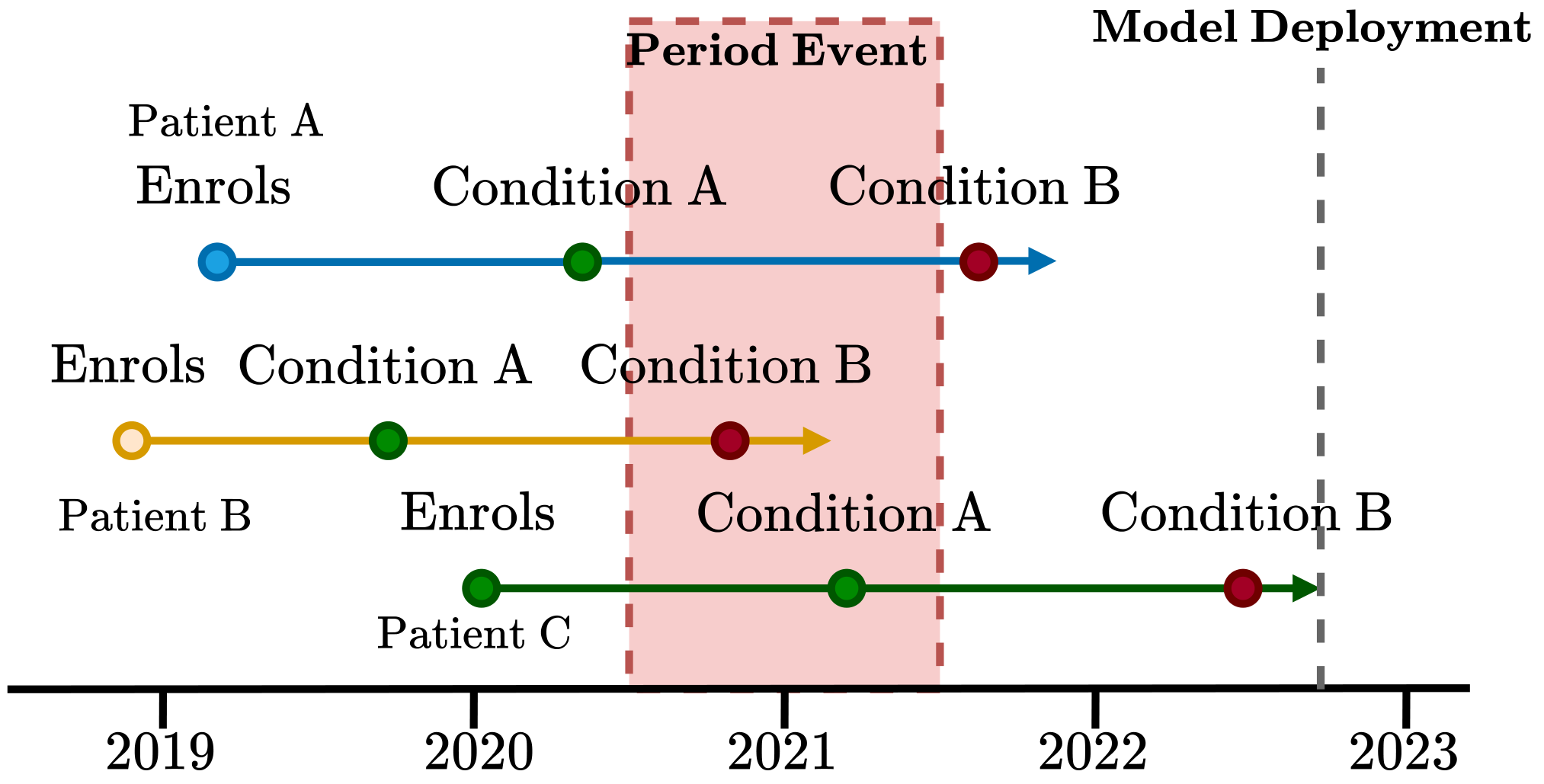}
\caption{Three patient records aligned in calendar time. At deployment, Patients A and B provide histories resembling Patient C's trajectory, but a shared period event changes the meaning of those histories and induces temporal drift.}
\label{fig:calendar-context-example}
\end{figure}

A multi-state model (MSM) represents movement through a directed graph
of recurrent, reversible, or absorbing clinical states
\citep{meiramachado2009multistate}. In continuous time, each permitted
transition has an instantaneous intensity, which determines transition
and state-occupation probabilities over any horizon. Neural history
encoders allow these intensities to depend on variable-length EHR
sequences
\citep{carrasco2023longitudinal,cottin2022idnetwork,groha2020survnode}.
Calendar drift may therefore affect both the encoded history and the
resulting transition intensities, with different effects across
transition routes. 

Age--Period--Cohort (APC) analysis
\citep{holford1983apc,clayton1987apc,carstensen2007apc}
represents temporal variation along age, calendar-period, and birth-cohort axes. Age captures variation associated with ageing, period captures
changes shared within a calendar environment, and cohort captures
variation shared by people born at similar times. Classical APC methods
were developed mainly for population-rate tables and repeated
cross-sections, yielding interpretable temporal functions under explicit
identification constraints but not longitudinal patient
representations. We use APC as a structured coordinate system for
within-history drift in neural prediction. %not as a causal decomposition.

This paper makes three contributions. 1) We frame within-history
temporal drift as a question of where calendar context should enter a
longitudinal neural risk model. Using age, period, and cohort
coordinates, we compare conditioning of event representations,
interactions with prior history, and transition-intensity outputs.
2) We conduct this comparison in neural multi-state models,
allowing temporal variation to differ across recurrent, reversible,
and absorbing transitions. 3) Through known-truth simulations and
temporally ordered HRS and SHARE evaluation, with additional SAIL
results, we examine predictive
usefulness, alignment with the generating mechanism, and recovery of
temporal structure as separate objectives.

\section{Related Work}

\textbf{Temporal distribution shift in health data.}
Clinical prediction models can degrade when patient mix, measurement,
coding, or treatment changes between development and use
\citep{subbaswamy2020shift}. Temporally partitioned EHR studies have
therefore evaluated reweighting, adaptation, transfer learning, and
pretrained representations
\citep{guo2022temporalshift,guo2023foundation,lee2023stable}.
Domain-generalisation methods instead learn across several source
environments, although their benefits are inconsistent in clinical
time-series and survival tasks
\citep{li2018metadg,zhang2021clinicaldg,pfisterer2022survivaldg}.
These approaches primarily study transfer across environments. We explore
where calendar context should act when temporal heterogeneity is
already embedded within longitudinal histories.

\textbf{Neural survival and multi-state histories.}
Neural extensions on survival modelling include
competing-risk distributions, transition-specific networks, latent
continuous-time dynamics, pseudo-value prediction, and multi-event
trajectory likelihoods
\citep{lee2018deephit,cottin2022idnetwork,groha2020survnode,
rahman2022mspseudo,lillelund2024mensa,men2026funcqnet}. To our knowledge, prior studies have not directly compared where absolute
calendar context should enter a history-aware multi-state pipeline, or
whether predictive gains correspond to faithful temporal recovery.

\textbf{APC and semi-structured hazard models.}
Classical age--period--cohort models estimate additive temporal
functions from event counts and person-time
\citep{carstensen2007apc}. Because \(c=p-a\), their separate levels and
linear trends are not identifiable; nonlinear curvature and local
contrasts are therefore natural identified targets
\citep{holford1983apc,clayton1987apc,kuang2008identification}.
Prior neural APC work either supplies \emph{estimated} APC functions to a
predictor or recovers them \emph{post hoc} from its predictions
\citep{breeden2023apcml,wang2024apcnn}. Semi-structured neural hazard
models instead estimate structured additive effects jointly with a
flexible neural component; piecewise-exponential formulations also
support competing-risk and multi-state settings
\citep{kopper2020semistructured,kopper2022deeppamm}. These formulations are not, by themselves, APC
models: their structured terms do not jointly parameterise age, period, and cohort or address the resulting APC identification problem. We
extend the semi-structured perspective by comparing calendar
conditioning at event representation, history interaction, and
transition-intensity output within the same pipeline. Among our routes, the output-head formulation is APC-constrained and directly inspectable.

\textbf{Time representation and interaction conditioning.}
Time can enter a neural sequence model as a scalar, learned lookup,
or continuous representation such as Time2Vec \cite{kazemi2019time2vec}.
Recent models represent absolute calendar time alongside relative
intervals or condition history interactions on temporal context
\cite{kang2026time,ma2026phat,lee2025dynamic}. Distribution-adaptive
forecasting also learns separate lookback/horizon normalisation
(Dish-TS; \citealp{fan2023dishts}) or timestamp-conditioned input/output
affine transformations (APT; \citealp{li2025apt}). Our study examines
structured APC conditioning across event representation, history
interaction, and transition-intensity routes in neural multi-state
risk prediction, evaluating predictive performance and recovery of
known temporal structure separately.

\section{Problem Formulation}

\paragraph{Continuous-Time Multi-State Histories.}
Let \(S_i(t)\in\mathcal S=\{1,\ldots,K\}\) denote patient \(i\)'s clinical
state at time \(t\), and let \(\mathbf E\in\{0,1\}^{K\times K}\) be the
directed adjacency matrix, where \(E_{k\ell}=1\) means that a transition from
state \(k\) to state \(\ell\) is permitted. We write
\(\mathcal E=\{(k,\ell):E_{k\ell}=1\}\) for all permitted transitions and
\(\mathcal E(k,\cdot)=\{(k,\ell):E_{k\ell}=1\}\) for the outgoing row of
state \(k\).
Before constructing the likelihood, each patient's follow-up is split
whenever the state or covariates change and at the event or censoring
time \cite{bender2018pammtools}. The resulting boundaries are
$\tau_{i0}<\tau_{i1}<\cdots<\tau_{iM_i}$, where $\tau_{i0}$ is the
patient-specific entry time. If observation begins after the analysis
origin, the likelihood is conditional on the patient having reached
$s_{i0}=S_i(\tau_{i0})$. For $m=0,\ldots,M_i-1$, define
\[
I_{im}=[\tau_{im},\tau_{i,m+1}), \qquad
\Delta\tau_{im}=\tau_{i,m+1}-\tau_{im}.
\]
We represent the record as
\begin{equation}
\mathcal D_i=
\left\{\left(\tau_{im},\tau_{i,m+1},s_{im},q_{i,m+1},
\delta_{im},\mathbf x_{im},\mathbf m_{im}\right)\right\}_{m=0}^{M_i-1}.
\label{eq:interval-data}
\end{equation}
Here \(s_{im}=S_i(\tau_{im})\in\mathcal S\) is the state at risk throughout
\(I_{im}\), while \(\mathbf x_{im}\) and \(\mathbf m_{im}\) are the covariates
and missingness indicators available at \(\tau_{im}\). If a transition occurs
at \(\tau_{i,m+1}\), then \(\delta_{im}=1\) and \(q_{i,m+1}\) is its destination;
otherwise, \(\delta_{im}=0\) and \(q_{i,m+1}=s_{im}\) by convention, including
at censoring, without asserting a post-censoring state. For
\(e=(k,\ell)\in\mathcal E\),
\[
y_{ime}
=\delta_{im}\mathbb I\{s_{im}=k,\ q_{i,m+1}=\ell\}.
\]

\paragraph{Transition Intensities and Generator.}
Let \(\mathcal H_{im}\) contain the states, transitions, exposures, and
covariates observed by \(\tau_{im}\). For each permitted outgoing transition
\(e=(s_{im},q)\), the model returns the positive transition intensity
\begin{equation}
\lambda_{ime}
=\lambda_e\!\left(
\tau_{im}\mid s_{im},\mathbf x_{im},\mathbf m_{im},
\mathcal H_{im};\theta
\right)>0.
\label{eq:interval-intensity}
\end{equation}
The intensities define the generator \(\mathbf Q_{im}\) by
\begin{equation}
Q_{im,k\ell}
=
\begin{cases}
\lambda_{im,(k,\ell)},
    & k\neq\ell,\ (k,\ell)\in\mathcal E,\\
0,
    & k\neq\ell,\ (k,\ell)\notin\mathcal E,\\
-\displaystyle\sum_{q:(k,q)\in\mathcal E}
    \lambda_{im,(k,q)},
    & k=\ell.
\end{cases}
\label{eq:generator}
\end{equation}
The generator is evaluated at the left boundary and held constant over \(I_{im}\):
\[
\mathbf Q_i(t)=\mathbf Q_{im},\qquad t\in I_{im},
\]
and recomputed at each observed interval boundary
\citep{meiramachado2009multistate}.
Dependence on \(\mathcal H_{im}\) allows transition intensities to depend on the
complete observed history rather than only the current state and
covariates. Let \(\boldsymbol\lambda_{im}\) collect the outgoing intensities for
state \(s_{im}\), in the same order as \(\mathbf y_{im}\), and let
\[
\Lambda_{im}
=\mathbf 1^\top\boldsymbol\lambda_{im}
=-Q_{im,s_{im}s_{im}}
\]
be the total exit rate. For event-observed histories, following the
piecewise-exponential construction of \citet{bender2018gam}, the mean
negative log-likelihood is
\begin{equation}
\mathcal L_{\mathrm{NLL}}(\theta)
=\frac{1}{N}\sum_{i=1}^{N}\sum_{m=0}^{M_i-1}
\left[
\underbrace{\Delta\tau_{im}\Lambda_{im}}_{\text{exposure term}}
-\underbrace{\mathbf y_{im}^{\top}\log\boldsymbol\lambda_{im}}_{\text{observed-event term}}
\right].
\label{eq:counting-nll}
\end{equation}

\paragraph{Forecasting from a landmark.}
At a landmark time \(t^\star\), the observed history and covariates are frozen,
while age and calendar period advance deterministically and cohort
remains fixed
\citep{vanhouwelingen2007,vanhouwelingenputter2008}.
For forecast-cell width \(\Delta_u\), let
\(G=\lceil H/\Delta_u\rceil\) and
\[
u_g=t^\star+\min\{g\Delta_u,H\},\qquad g=0,\ldots,G.
\]
These boundaries partition the horizon into intervals
\([u_g,u_{g+1})\). At each \(u_g\), the generator
\(\mathbf Q_{ig}\) is reevaluated using the frozen landmark information
and the age and period at that boundary, then held constant over the
interval. Thus,
\begin{equation}
\mathbf P_i(t^\star,t^\star+H)
=
\overrightarrow{\prod}_{g=0}^{G-1}
\exp\!\left\{(u_{g+1}-u_g)\mathbf Q_{ig}\right\},
\label{eq:landmark-forecast}
\end{equation}
where the product is ordered chronologically
\citep{jackson2011}. Future events, measurements, and covariates are
not appended to the landmark history.

\paragraph{APC effects and identifiability.}
At interval $m$, age $a_{im}$,
period $p_{im}$, and cohort $c_i$ satisfy $c_i=p_{im}-a_{im}$, so
additive APC effects require identification constraints. We retain
centred age and net temporal drift as the two linear coordinates and
constrain each nonlinear function to have zero mean and slope over its
knot grid.

\section{Locations for Calendar Conditioning}

\begin{figure*}[t]
\centering
\includegraphics[width=\textwidth,height=0.379960788973\textwidth]{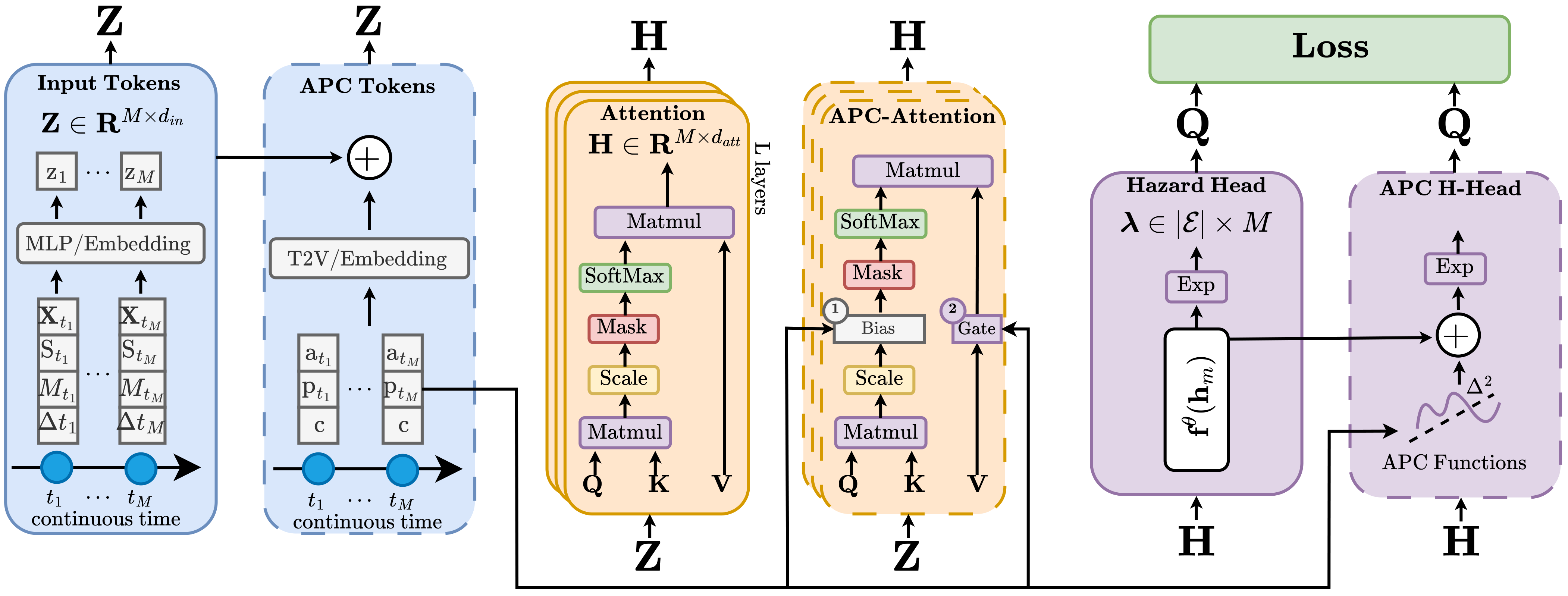}
\caption{Locations for calendar conditioning in the shared neural
multi-state pipeline. Solid components are common to all models and
dashed components show the temporal route.
{\nAPCr} conditions recorded-event representations, {\nAPCa} conditions
interaction with history, and {\nAPCh} adds an explicit APC-constrained temporal
contribution to the transition-intensity output.}
\label{fig:model_framework}
\end{figure*}

We compare three calendar-conditioning routes within the same neural
multi-state model, holding the backbone, non-temporal inputs, and
likelihood fixed. \nAPCr conditions event
representations, \nAPCa conditions interaction with
prior history, and \nAPCh adds an APC-constrained
term to each transition intensity. Because each route requires a
location-specific parameterisation, we compare mechanism-aligned
conditioning families rather than architectural placement alone. Since $c=p-a$, only two APC coordinates
are independent; for \nAPCr and
\nAPCa, their joint use is predictive rather than an
identified decomposition. We additionally evaluate \nAPCrah which activates all three conditioning routes and uses low-rank APC output head.

\paragraph{nAPCr: APC in the Event Representation.}

{{\nAPCr}} attaches the temporal context to each event before history encoding.
Let \(x^A_{im}=a_{im}\), \(x^P_{im}=p_{im}\), and \(x^C_{im}=c_i\).
A separate continuous Time2Vec map, denoted \(T_X\), is applied to each standardized axis
\citep{kazemi2019time2vec}, and the projected encodings are added to the
APC-free token:
\begin{equation}
\mathbf z^{\mathrm{nAPCr}}_{im}=\mathbf z^0_{im}
+\sum_{X\in\{A,P,C\}}T_X(x^X_{im}).
\label{eq:time2vec-input}
\end{equation}
This route targets changes in the meaning of the
recorded history, such as a diagnosis code carrying different
information under different coding regimes. Its temporal dependence
remains distributed within the history representation.

\paragraph{nAPC-a: Calendar-Conditioned History Interaction.}

{\nAPCa} lets temporal context alter the information contributed by each historical token through value gating and additive attention-logit biases. The value-gating component modifies the value vector (\circleletter{2} in Figure \ref{fig:model_framework}):
\begin{equation}
\widetilde{\mathbf v}_{in}
=
\left[
1+\tanh\!\left\{
\sum_{j\in\{A,P,C\}}T_j^V(x^j_{in})
\right\}
\right]\odot\mathbf v_{in}.
\label{eq:apc-value-gate}
\end{equation}
The gate rescales each coordinate of the value vector, changing what a historical event contributes once it
is attended to. For attention head \(h\), calendar context can also enter as an additive logit
bias (\circleletter{1} in Figure \ref{fig:model_framework}). Specifically,
we augment scaled dot-product attention \citep{vaswani2017attention}
with additive temporal biases, related to distance-biased attention
and temporal event attention \citep{press2022alibi,zuo2020thp}.
Writing \(M_{mn}=0\) for \(n\leq m\) and \(-\infty\) otherwise,
\begin{equation}
\begin{aligned}
\ell_{imn}^{(h)}
={}&\frac{\widetilde{\mathbf q}_{im}^{(h)}
\bigl(\widetilde{\mathbf k}_{in}^{(h)}\bigr)^\top}{\sqrt{d_k}}+M_{mn}\\
&+\underbrace{R_h(\Delta t_{mn})}_{\text{recency}}
+\underbrace{E_h(p_{in})}_{\text{historical era}}
+\underbrace{I_h(p_{im},p_{in})}_{\text{cross-era interaction}},
\end{aligned}
\label{eq:disentangled-calendar-lag-bias}
\end{equation}
The recency term captures elapsed time, the historical-era term
distinguishes events recorded in different calendar environments, and
the cross-era term allows the relevance of a past event to change with
the period at which prediction is made.
The interaction route can combine the value gate with recency,
historical-era, and cross-era attention terms. The causal mask
continues to exclude future tokens.

\paragraph{{\nAPCh}: Transition-Specific APC Heads.}

{\nAPCh} keeps the temporal contribution separate from the neural
history score and introduces it directly at the transition-intensity
output. Let \(\eta^0_{ime}=g_e(\mathcal H_{im},s_{im},\mathbf z_{im},\mathbf m_{im})\)
denote the calendar-unaware neural predictor for transition \(e\). The
log-intensity is
\begin{equation}
\log \lambda_{ime}
=
\eta^0_{ime}
+
D_{\phi,e}(a_{im},p_{im},c_i),
\label{eq:napch-intensity}
\end{equation}
where
\begin{equation}
\begin{aligned}
D_{\phi,e}(a_{im},&p_{im},c_i)
={}d^A_e a^z_{im}+d^T_e p^z_{im}\\
&+f^\circ_{e,A}(a_{im})
+f^\circ_{e,P}(p_{im})
+f^\circ_{e,C}(c_i).
\end{aligned}
\label{eq:additive-apc-head}
\end{equation}
Here \(A\), \(P\), and \(C\) denote the age, period, and cohort axes,
and \(a^z_{im}\) and \(p^z_{im}\) are centred and standardised age and
period coordinates. Each nonlinear function \(f^\circ_{e,j}\), for
\(j\in\{A,P,C\}\), is represented by its values on a fixed knot grid
and evaluated between knots by linear interpolation. Because \(c=p-a\),
the separate levels and linear trends of the three
APC axes are not identifiable. We therefore retain two
transition-specific linear coordinates, \(d^A_e\) and \(d^T_e\), where
the latter represents estimable net linear temporal drift, and constrain
each nonlinear curve to have zero mean and zero linear slope over its
knot grid. Let \(\mathcal C_j:\mathbb R^{K_j}\to\mathbb R^{K_j}\)
denote the residual-making operator that subtracts the least-squares
constant and linear trend on the axis-\(j\) knot grid.
The resulting functions are identified with respect to the APC
level-and-linear-trend aliasing within the additive head, rather than
as a unique causal decomposition of age, period, and cohort. These
constraints do not guarantee unique allocation of calendar-associated
signal between the additive head and the flexible neural history score.

We consider two parameterisations of the nonlinear curves within the
{\nAPCh} family. The independent variant, denoted
\texttt{{\nAPCh}-Ind}, assigns a separate coefficient vector
\(\boldsymbol\theta^j_e\in\mathbb R^{K_j}\) to every transition and APC
axis; its entries are the function values at the \(K_j\) knots
(equivalently, coefficients of the piecewise-linear hat basis):
\begin{equation}
\mathbf f^\circ_{e,j}
=
\mathcal C_j\!\left(\boldsymbol\theta^j_e\right).
\label{eq:independent-apc-curve}
\end{equation}
Here \(\mathbf f^\circ_{e,j}\) stores the projected curve values, and
the scalar \(f^\circ_{e,j}(\cdot)\) in
Equation~\eqref{eq:additive-apc-head} is their piecewise-linear
interpolant.
This is the neural-history GAM construction: an unrestricted neural
history score is combined with independent transition-specific additive
APC smooths.

The low-rank variant, denoted \texttt{{\nAPCh}-LR}, instead
shares nonlinear curvature across transitions. For each APC axis \(j\),
the model learns \(R_j\) shared component-value vectors
\(\mathbf b^j_r\in\mathbb R^{K_j}\), constructed by integrating learned
second differences. The curve for transition \(e\) is
\begin{equation}
\mathbf f^\circ_{e,j}
=
\mathcal C_j\!\left(
\sum_{r=1}^{R_j}
w^j_{er}\mathbf b^j_r
+
\boldsymbol\epsilon^j_e
\right),
\label{eq:shared-apc-curve}
\end{equation}
following the latent-function construction of rank-reduced GAMs
\citep{lin2019rank}. The scalar \(w^j_{er}\) determines the contribution
of shared component \(r\) to transition \(e\), while
\(\boldsymbol\epsilon^j_e\in\mathbb R^{K_j}\) provides a
transition-specific correction at each knot. Setting
\(\boldsymbol\epsilon^j_e=\mathbf 0\) imposes strictly rank-\(R_j\)
curvature. Allowing penalised corrections gives a shared low-rank
component with limited transition-specific departure.
The residual is not subject to a hard subspace constraint, so this is a
low-rank-plus-shrinkage parameterisation rather than an algebraically
identified matrix factorisation: in principle, the shared component
could be set to zero and absorbed by
\(\boldsymbol\epsilon^j_e\). The \(\lambda_\epsilon\) penalty below
discourages precisely that allocation.

For \texttt{{\nAPCh}-LR}, the auxiliary penalty for axis \(j\) is
\begin{equation}
\begin{aligned}
\mathcal L_{\mathrm{aux}}^{(j)}
={}&\lambda_w\operatorname{mean}_{e,r}\!\left[(w^j_{er})^2\right]
+\lambda_\epsilon\operatorname{mean}_{e,k}\!\left[(\epsilon^j_{e,k})^2\right]\\
&+\lambda_s\operatorname{mean}_{e,k}\!\left[
\bigl(\Delta^2 f^\circ_{e,j,k}\bigr)^2\right],
\end{aligned}
\label{eq:apc-head-regularization}
\end{equation}
where \(f^\circ_{e,j,k}\) is the final projected curve value at knot
\(k\). The first term regularises the transition-specific mixture
weights, the second shrinks deviations from the shared low-rank
component towards zero, and the third controls the roughness of the
final transition-specific curves through a discrete second-difference
penalty \citep{eilers1996flexible}. For \texttt{{\nAPCh}-Ind}, only the final
roughness penalty is applied to each independently estimated curve.
Interpretation is based on the final transition-specific functions
\(f^\circ_{e,j}\), rather than on the individual shared components
\(\mathbf b^j_r\), whose signs, ordering, and scales are not uniquely
identified.

\begin{table*}[t]
\centering
\begingroup
\small
\setlength{\tabcolsep}{0.35mm}
\begin{tabular}{@{}l*{15}{c}@{}}
\toprule
& \multicolumn{5}{c}{Outcome drift} & \multicolumn{5}{c}{Covariate drift} & \multicolumn{5}{c}{Concept drift} \\
\cmidrule(lr){2-6}\cmidrule(lr){7-11}\cmidrule(l){12-16}
Method & \shortstack{AUROC\\$\uparrow$} & \shortstack{Event NLL\\$\downarrow$} & \shortstack{IBS\\$\downarrow$} & \shortstack{O/E\\$\to1$} & \shortstack{Ctr.\\$\downarrow$} & \shortstack{AUROC\\$\uparrow$} & \shortstack{Event NLL\\$\downarrow$} & \shortstack{IBS\\$\downarrow$} & \shortstack{O/E\\$\to1$} & \shortstack{Ctr.\\$\downarrow$} & \shortstack{AUROC\\$\uparrow$} & \shortstack{Event NLL\\$\downarrow$} & \shortstack{IBS\\$\downarrow$} & \shortstack{O/E\\$\to1$} & \shortstack{Ctr.\\$\downarrow$} \\
\midrule
Age only & 0.772 & 1.281 & 0.276 & 0.105 & 0.823 & 0.746 & 1.150 & 0.252 & 0.453 & 0.319 & 0.599 & 1.401 & 0.318 & 0.274 & 0.670 \\
{\nAPCr} & 0.766 & 1.051 & 0.235 & 1.082 & 0.280 & 0.743 & 1.102 & 0.246 & 0.944 & 0.298 & 0.775 & 1.213 & 0.273 & \textbf{1.016} & 0.271 \\
{\nAPCa} & 0.784 & \textbf{1.049} & \textbf{0.235} & 1.163 & 0.255 & 0.756 & \textbf{1.098} & \textbf{0.245} & \textbf{0.973} & 0.269 & 0.778 & 1.212 & 0.273 & 1.139 & 0.204 \\
{\nAPCh}\texttt{-LR} & 0.798 & 1.054 & 0.235 & 1.832 & 0.233 & \textbf{0.760} & 1.108 & 0.246 & 0.664 & 0.238 & 0.610 & 1.273 & 0.279 & 1.316 & 0.226 \\
{\nAPCh}\texttt{-Ind} & \textbf{0.800} & 1.104 & 0.241 & 0.351 & \textbf{0.223} & 0.757 & 1.168 & 0.256 & 0.407 & \textbf{0.234} & 0.590 & 1.325 & 0.293 & 0.561 & 0.245 \\
{\nAPCrah} & 0.779 & 1.051 & 0.235 & \textbf{1.065} & 0.228 & 0.754 & 1.100 & 0.246 & 0.861 & 0.236 & \textbf{0.784} & \textbf{1.210} & \textbf{0.273} & 1.113 & \textbf{0.177} \\
APC-GAM & 0.778 & 1.155 & 0.249 & 0.185 & 0.577 & 0.755 & 1.221 & 0.269 & 0.278 & 0.236 & 0.671 & 1.289 & 0.286 & 0.440 & 0.468 \\
Recal. I & 0.760 & 1.054 & 0.235 & 0.790 & 0.837 & 0.726 & 1.128 & 0.248 & 0.568 & 0.345 & 0.542 & 1.297 & 0.285 & 0.760 & 0.683 \\
Recal. I+S & 0.756 & 1.059 & 0.235 & 0.802 & 0.789 & 0.724 & 1.126 & 0.248 & 0.625 & 0.334 & 0.616 & 1.251 & 0.278 & 0.797 & 0.731 \\
\bottomrule
\end{tabular}
\endgroup
\caption{Smooth-profile synthetic results from five independent 20,000-patient populations, using one selected temporal-holdout fit per method and population. I/I+S denote intercept/intercept+slope recalibration. Values are population means; bold identifies the best unrounded mean, without significance markings. AUROC and O/E concern one-year death risk; event NLL is the patient-mean all-transition post-cutoff sequence loss; IBS is the IPCW full-state Brier integral over 0--2 years, divided by two. Ctr. measures supported complete-model trajectory recovery, separately from direct head-component recovery. Forecast and recovery scores use the same saved checkpoints.}
\label{tab:synthetic-main}
\end{table*}

\begin{table*}[t]
\centering
\footnotesize
\setlength{\tabcolsep}{3pt}
\begin{tabular}{lrrrrrrrrrr}
\toprule
& \multicolumn{5}{c}{HRS} & \multicolumn{5}{c}{SHARE} \\
\cmidrule(lr){2-6}\cmidrule(lr){7-11}
Method & AUROC $\uparrow$ & NLL $\downarrow$ & Brier $\downarrow$ & AUPRC $\uparrow$ & ECE $\downarrow$ & AUROC $\uparrow$ & NLL $\downarrow$ & Brier $\downarrow$ & AUPRC $\uparrow$ & ECE $\downarrow$ \\
\midrule
\multicolumn{11}{l}{Cutoff 2020.0} \\
Age only & 0.791 & 0.772 & 0.393 & 0.477 & 0.038 & 0.805 & 0.634 & 0.316 & 0.463 & 0.019 \\
nAPC-$r$ & 0.811$^{\dagger}$ & 0.734$^{\dagger}$ & 0.371$^{\dagger}$ & 0.513$^{\dagger}$ & 0.024$^{\dagger}$ & 0.807$^{\dagger}$ & 0.623$^{\dagger}$ & 0.310$^{\dagger}$ & 0.465$^{\dagger}$ & \textbf{0.005}$^{\dagger}$ \\
nAPC-$a$ & 0.805$^{\dagger}$ & 0.732$^{\dagger}$ & 0.374$^{\dagger}$ & 0.501$^{\dagger}$ & 0.014$^{\dagger}$ & 0.806 & 0.627$^{\dagger}$ & 0.312$^{\dagger}$ & 0.463 & 0.010$^{\dagger}$ \\
nAPC-$h$ (LR) & \textbf{0.811}$^{\dagger}$ & \textbf{0.713}$^{\dagger}$ & \textbf{0.364}$^{\dagger}$ & \textbf{0.515}$^{\dagger}$ & \textbf{0.009}$^{\dagger}$ & 0.806$^{\dagger}$ & 0.625$^{\dagger}$ & 0.310$^{\dagger}$ & 0.465$^{\dagger}$ & 0.008$^{\dagger}$ \\
nAPC-$h$ (Ind.) & 0.806$^{\dagger}$ & 0.727$^{\dagger}$ & 0.372$^{\dagger}$ & 0.504$^{\dagger}$ & 0.019$^{\dagger}$ & 0.806 & 0.627$^{\dagger}$ & 0.311$^{\dagger}$ & 0.462 & 0.010$^{\dagger}$ \\
nAPC-$r{+}a{+}h$ & 0.809$^{\dagger}$ & 0.722$^{\dagger}$ & 0.369$^{\dagger}$ & 0.509$^{\dagger}$ & 0.011$^{\dagger}$ & 0.808$^{\dagger}$ & \textbf{0.622}$^{\dagger}$ & \textbf{0.310}$^{\dagger}$ & 0.467$^{\dagger}$ & 0.007$^{\dagger}$ \\
Recal. I ($T{-}2$ base) & 0.794$^{\dagger}$ & 0.813 & 0.395 & 0.470 & 0.036 & \textbf{0.808}$^{\dagger}$ & 0.627$^{\dagger}$ & 0.311$^{\dagger}$ & 0.469$^{\dagger}$ & 0.013$^{\dagger}$ \\
Recal. I+S ($T{-}2$ base) & 0.795$^{\dagger}$ & 0.769 & 0.386$^{\dagger}$ & 0.465 & 0.027$^{\dagger}$ & 0.808$^{\dagger}$ & 0.625$^{\dagger}$ & 0.311$^{\dagger}$ & \textbf{0.470}$^{\dagger}$ & 0.012$^{\dagger}$ \\
APC panel GAM & 0.786 & 0.745$^{\dagger}$ & 0.381$^{\dagger}$ & 0.490$^{\dagger}$ & 0.019$^{\dagger}$ & 0.796 & 0.640 & 0.317 & 0.455 & 0.012$^{\dagger}$ \\
Recal. I+S ($T$ base) & 0.793$^{\dagger}$ & 0.788 & 0.385$^{\dagger}$ & 0.478 & 0.032$^{\dagger}$ & 0.807$^{\dagger}$ & 0.625$^{\dagger}$ & 0.310$^{\dagger}$ & 0.469$^{\dagger}$ & 0.011$^{\dagger}$ \\
\midrule
\multicolumn{11}{l}{Cutoff 2022.0} \\
Age only & 0.817 & 0.698 & 0.352 & 0.515 & 0.031 & 0.820 & 0.578 & 0.285 & 0.474 & 0.022 \\
nAPC-$r$ & 0.826$^{\dagger}$ & 0.675$^{\dagger}$ & 0.340$^{\dagger}$ & 0.530$^{\dagger}$ & 0.022$^{\dagger}$ & 0.820 & 0.569$^{\dagger}$ & 0.280$^{\dagger}$ & 0.474 & 0.013$^{\dagger}$ \\
nAPC-$a$ & 0.829$^{\dagger}$ & 0.668$^{\dagger}$ & 0.338$^{\dagger}$ & 0.533$^{\dagger}$ & 0.020$^{\dagger}$ & 0.820 & 0.571$^{\dagger}$ & 0.281$^{\dagger}$ & 0.474 & 0.014$^{\dagger}$ \\
nAPC-$h$ (LR) & 0.829$^{\dagger}$ & 0.658$^{\dagger}$ & 0.334$^{\dagger}$ & \textbf{0.539}$^{\dagger}$ & \textbf{0.011}$^{\dagger}$ & 0.820 & 0.567$^{\dagger}$ & \textbf{0.279}$^{\dagger}$ & \textbf{0.476} & 0.011$^{\dagger}$ \\
nAPC-$h$ (Ind.) & \textbf{0.830}$^{\dagger}$ & \textbf{0.657}$^{\dagger}$ & \textbf{0.333}$^{\dagger}$ & 0.538$^{\dagger}$ & 0.013$^{\dagger}$ & 0.819 & 0.568$^{\dagger}$ & 0.279$^{\dagger}$ & 0.476 & 0.011$^{\dagger}$ \\
nAPC-$r{+}a{+}h$ & 0.828$^{\dagger}$ & 0.665$^{\dagger}$ & 0.338$^{\dagger}$ & 0.534$^{\dagger}$ & 0.016$^{\dagger}$ & \textbf{0.820} & \textbf{0.567}$^{\dagger}$ & 0.279$^{\dagger}$ & 0.473 & 0.011$^{\dagger}$ \\
Recal. I ($T{-}2$ base) & 0.807 & 0.771 & 0.358 & 0.498 & 0.035 & 0.817 & 0.570$^{\dagger}$ & 0.279$^{\dagger}$ & 0.472 & 0.009$^{\dagger}$ \\
Recal. I+S ($T{-}2$ base) & 0.812 & 0.705 & 0.350 & 0.490 & 0.019$^{\dagger}$ & 0.817 & 0.569$^{\dagger}$ & 0.279$^{\dagger}$ & 0.472 & \textbf{0.007}$^{\dagger}$ \\
APC panel GAM & 0.791 & 0.701 & 0.354 & 0.501 & 0.013$^{\dagger}$ & 0.813 & 0.574$^{\dagger}$ & 0.282$^{\dagger}$ & 0.466 & 0.009$^{\dagger}$ \\
Recal. I+S ($T$ base) & 0.815 & 0.713 & 0.347$^{\dagger}$ & 0.508 & 0.026 & 0.818 & 0.570$^{\dagger}$ & 0.280$^{\dagger}$ & 0.473 & 0.008$^{\dagger}$ \\
\bottomrule
\end{tabular}
\caption{Forecasting recorded four-state health at all available post-cutoff assessments from frozen histories. Scores pool five held-out participant folds with equal total weight per participant; AUROC, AUPRC and ECE are macro-averaged across states. Brier is summed occupancy error, not IBS. Recent pre-cutoff recalibration I/I+S uses the stated base-training cutoff. The history-free APC panel GAM holds the fitted period contribution at its boundary outside training support. Bold: numerical best within each dataset/cutoff. $\dagger$: favorable unadjusted $p<0.05$ versus Age using existing two-sided paired participant-cluster Wald tests, conditional on fitted models; these tests omit repeated-training uncertainty. Full counts and protocol are given in the text.}
\label{tab:hrs_share_main}\label{tab:real-main}
\end{table*}

\section{Experiments}
We evaluate known-truth simulations and three health datasets using
time-respecting prediction protocols.
Simulations cover transition-rate (outcome), latent-covariate-distribution,
and covariate-effect (concept) drift; the comparisons reported here use
smooth profiles in five independent populations of 20,000 patients. Each population uses
one selected fit: pre-2020 partition 0 is validation and the other four
partitions are training, without a subsequent all-development refit.
All patients active in a transient state at
2020 enter future evaluation, including patients observed during
development; future outcomes are held out. Landmark occupancy forecasts
freeze observed clinical history and covariates, advance age and period
at fixed cohort, and re-query each candidate source state on quarter-year
cells over 0--2 years.
HRS and SHARE provide the primary real-data evaluation.
The Health and Retirement Study (HRS) and Survey of Health, Ageing and
Retirement in Europe (SHARE) \citep{sonnega2014hrs,boerschsupan2013share}
forecast robust health, instrumental-activity disability,
basic-activity disability, and death at recorded assessments.
At each cutoff (2020 or 2022), one participant fold is held out for
test, the next for pre-cutoff validation, and three for training;
preprocessing and model selection use pre-cutoff data only. The neural
models use dimension 48, four attention heads, two layers, dropout .1,
batch size 128, AdamW learning rate .001, weight decay $2\times10^{-5}$,
clipping at 10, and pre-cutoff validation stopping within 100 epochs.
Training samples one target per SHARE participant and up to two per HRS
participant, with eligible prior histories; no final training-plus-validation
refit is performed. Models use the censored panel-observation likelihood,
propagating generators on half-year cells. Forecasts freeze each person's pre-cutoff history and
use all available later recorded assessments, through 2023 for HRS and
2022 for SHARE. These are not fixed two-year individual horizons.
At cutoff 2020, the scored HRS and SHARE populations contain 17,515
participants/29,958 assessments and 63,338/82,287, respectively; at
cutoff 2022 they contain 13,888/13,888 and 45,049/45,049.
The cutoff panels contain different eligible populations and are not
paired with one another. All methods within a dataset/cutoff score the
same held-out participants and assessment endpoints. These
assessment-conditioned endpoints are not a complete-population
mortality surveillance target.
SAIL uses three patient folds and a 2017 cutoff \citep{ford2009sail}.

The scenario labelled covariate drift changes the period-dependent
distribution of a latent covariate $Z$, while holding the outcome rule
conditional on $Z$ fixed. Models observe noisy measurements $X$.
Consequently, changing $P(Z\mid p)$ can also change $P(Y\mid X,p)$;
this is latent covariate drift, not a claim of pure covariate shift
with invariant $P(Y\mid X)$. The concept-drift scenario additionally
changes the latent covariate--outcome relationship.

For baselines, Age only uses the shared neural history backbone with age but without period or cohort conditioning. APC-GAM is a separately fitted, history-free additive log-intensity model with covariate and APC terms. It uses an event likelihood for simulations and a panel likelihood for HRS/SHARE; its design, penalties, and smoothing selection differ from the neural models. Following temporal recalibration for survival and competing-risk models
\citep{booth2020temporal,booth2023competing}, we freeze the Age-only
model and estimate either transition-specific intercepts or intercepts
and calibration slopes from recent completed observations. The former
updates overall transition rates; the latter also rescales predicted
risk contrasts \citep{vanhouwelingen2000validation}. For clinical cutoff
$T$, the $T-2$-base I/I+S rows adapt frozen earlier Age models on recently
completed pre-cutoff segments; the $T$-base I+S row adapts the same-cutoff
Age model. I fixes slope to one; I+S estimates transition intercepts and
slopes with Gaussian penalties. The clinical nine-edge panel GAM selects
smoothing using completed frozen-origin temporal validation and holds
its full fitted period contribution, linear and nonlinear, at the
training boundary outside support, for both datasets and cutoffs.
Synthetic recalibration instead uses an Age base trained before 2018
and completed 2018--2020 adaptation observations; it is not fitted on
top of the table's pre-2020 Age checkpoint.

Forecasting is assessed using NLL, Brier score, AUROC, and calibration
metrics appropriate to each target. For HRS/SHARE, predictions from five disjoint test folds are pooled,
with equal total scoring weight per participant: participant $i$ has
weight $1/N$, split as $1/(Nn_i)$ over their $n_i$ assessment endpoints.
AUROC, tied-score average precision (AUPRC), and ten-equal-width-bin ECE
are macro-averaged across four states; NLL is mean negative log observed
endpoint-state probability, and Brier sums squared occupancy error
across states (range 0--2).
Table~\ref{tab:hrs_share_main} daggers indicate favorable two-sided
paired participant-cluster Wald tests against Age (unadjusted
$p<.05$), conditional on fitted models. Analytic score influences are
summed within participant before forming paired standard errors;
95\% Wald intervals are the difference $\pm1.96$ standard errors. AUROC
tie groups and ECE bins are fixed, and nonregular ECE cases receive no
significance markers. These first-order comparisons exclude repeated
training and exploratory model-selection uncertainty. For the highlighted
2020-cutoff NLL comparisons, Method minus Age is $-0.05919$
(95\% CI $[-0.06469,-0.05369]$) for HRS head-LR and $-0.01173$
($[-0.01310,-0.01035]$) for SHARE combined conditioning.
Synthetic metrics distinguish one-year death AUROC/O/E,
patient-mean all-transition event NLL, and IPCW full-state IBS
integrated over 0--2 years and divided by two. Event NLL conditions on
observed post-cutoff history prefixes (Eq.~\eqref{eq:counting-nll});
it is distinct from the frozen-origin occupancy forecast and freezes
the clinical covariate while averaging sequence loss per patient.
IPCW IBS uses the trapezoidal rule on $0,.25,\ldots,2$, zero time-zero
Brier, and division by two; censoring weights use pre-cutoff development
data and the full test denominator. Table~\ref{tab:synthetic-main} reports
descriptive population means, with boldface for numerical best means
and no inferential markers.
SAIL results are descriptive three-fold means; no significance
markers are inferred from the aggregate summaries alone. Endpoint Brier scores and time-integrated Brier scores
are labelled separately.

Synthetic recovery queries complete-model log intensities on identical
supported five-token histories, with half-year token spacing and
$a=p-c$ at every token. Mortality-macro responses first average the
three transient-to-death log intensities. Longitudinal probes fix cohort
1950 and vary current period over 2012--2019.5 in half-year steps;
cross-sectional probes fix current period 2019.5 and vary cohort over
1938--1972 in two-year steps. The historical
token window moves consistently with every query. Fitted and reference
responses receive the same discrete centring and least-squares linear
detrending on each query grid. Ctr.\ averages absolute errors of four
band-versus-control contrasts: $P^+$ uses $2014\le p<2017$, $P^-$ uses
$p\ge2018$ on the longitudinal grid, $C^+$ uses $1944\le c<1956$, and
$C^-$ uses $1958\le c<1970$ on the cross-sectional grid; each axis uses one common control set containing the queried
coordinates outside the union of its positive and negative bands. The
latent-covariate reference uses the stipulated Gaussian AR(1) posterior
given five observed $x=0$ measurements, without additional
survival/state-history filtering; it is a controlled generator-response
reference, not an exact full-history Bayes oracle. These known-truth
comparisons apply only to synthetic data. Explicit heads additionally
expose inspectable component curves, while representation and attention
routes are compared through complete-model responses.

\paragraph{Synthetic forecasting and recovery.}
Table~\ref{tab:synthetic-main} shows that the preferred route depends
on mechanism and metric. In Outcome-smooth, attention conditioning has
the lowest event NLL (1.049) and IBS (.235), whereas the independent
head has the highest death AUROC (.800) and lowest trajectory Ctr.
In Concept-smooth, representation, attention, and combined conditioning
improve proper losses over the additive heads; the combined model
has the lowest NLL, IBS, and Ctr. In latent Covariate-smooth, attention
has the lowest proper losses, while the independent head has lower
Ctr. but worse NLL/IBS than Age. Calendar conditioning therefore does
not uniformly improve every score.
Forecasting and temporal recovery are reported separately: a lower
Ctr.\ does not establish better probabilistic prediction.
Recent-window recalibration can update transition-specific rates or
rescale predicted contrasts, but cannot generally represent a changing
history--outcome relationship.

\paragraph{Real-data forecasting.}
HRS and SHARE provide positive, metric-dependent forecasting evidence
(Table~\ref{tab:hrs_share_main}). At cutoff 2020, HRS head-LR reduces
NLL/Brier from .772/.393 to .713/.364, increases macro AUROC/AUPRC from
.791/.477 to .811/.515, and reduces ECE from .038 to .009. SHARE combined
conditioning reduces NLL/Brier from .634/.316 to .622/.310 and ECE from
.019 to .007, with smaller AUROC/AUPRC gains (.805/.463 to .808/.467).
All five comparisons in each example have favorable nominal paired
tests against Age. Proper-score gains also occur at cutoff 2022, but
SHARE discrimination changes are small and not consistently
significant. Recalibration and GAM are useful controls; no route
dominates every comparator and metric.

As additional dated transport evidence, unchanged 2018 models evaluated
on April 2020--2021 assessments give HRS NLL/Brier .811/.411 to
.723/.364 (head-LR), and SHARE .716/.359 to .696/.345 (representation).
This restriction contains 14,174 HRS and 15,028 SHARE participants/endpoints,
with median durations from the last clinical origin of 4.0 and 4.5 years,
respectively. This post hoc calendar-window restriction changes the
target population; it is not combined with the main-table tests or
interpreted as causal COVID-19 identification or a two-year individual
forecast.
The three-fold SAIL results likewise show metric-dependent
benefits. Relative to Age-only, representation conditioning increased
AUROC from .8122 to .8771; attention/value conditioning reduced NLL
from .18285 to .16761 and IBS from .04521 to .04364. The combined route
had IBS .04360, while the additive APC GAM had the lowest ECE (.00401).
These descriptive results do not identify a uniformly superior route.

\begin{table}[t]
\centering\footnotesize
\setlength{\tabcolsep}{3pt}
\begin{tabular}{lrrrr}
\toprule
Method & AUROC $\uparrow$ & NLL $\downarrow$ & IBS $\downarrow$ & ECE $\downarrow$ \\
\midrule
Age only & 0.8122 & 0.1829 & 0.0452 & 0.0071 \\
{\nAPCr} & \textbf{0.8771} & 0.1837 & 0.0446 & 0.0159 \\
{\nAPCa} (value) & 0.8510 & \textbf{0.1676} & 0.0436 & 0.0067 \\
{\nAPCh} & 0.8321 & 0.1910 & 0.0511 & 0.0045 \\
{\nAPCrah} & 0.8697 & 0.1745 & \textbf{0.0436} & 0.0105 \\
APC-GAM & 0.8379 & 0.1849 & 0.0506 & \textbf{0.0040} \\
Neural-history GAM & 0.8749 & 0.1955 & 0.0463 & 0.0208 \\
\bottomrule
\end{tabular}
\caption{SAIL three-fold mean scores. Bold denotes the numerical best mean; no inferential significance is assigned from aggregate summaries. The cohort-specific NLL and reported IBS are distinct from the HRS/SHARE assessment scores.}
\label{tab:sail-main}
\end{table}

\begin{figure}[!t]
\centering
\includegraphics[width=\columnwidth]{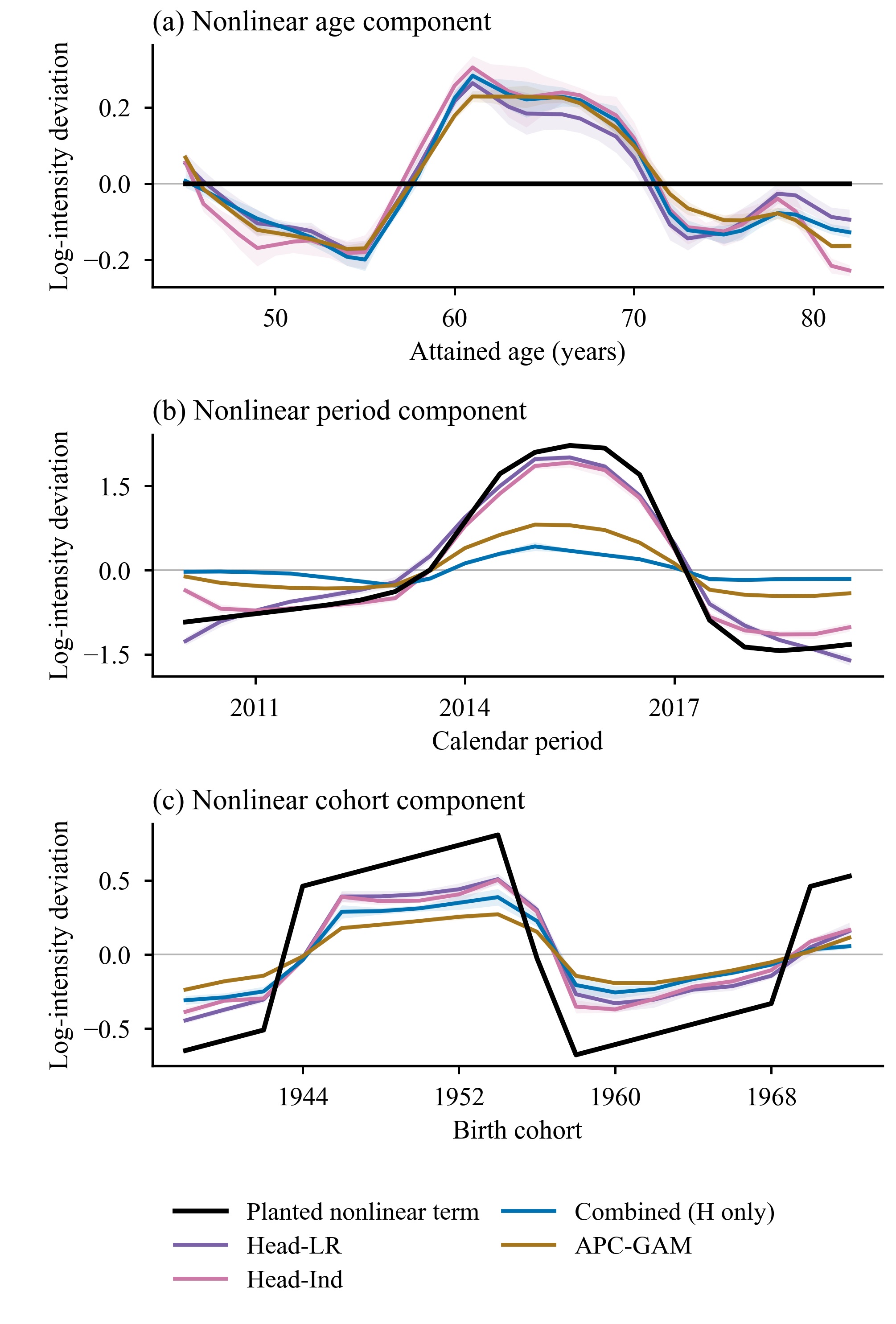}
\caption{Explicit APC-head components in Outcome-smooth. Panels show centred, detrended nonlinear age, period and cohort log-intensity terms, averaged across the three transient-to-death transitions. Lines are means across five independent populations; bands show one sample population SD. Combined shows its H component only. The planted age law is linear, hence its nonlinear departure is zero; linear coefficients are not shown. These components do not uniquely allocate temporal signal between the head and neural history score.}
\label{fig:apc-output-functions}
\end{figure}

\begin{figure}[!t]
\centering
\includegraphics[width=\columnwidth]{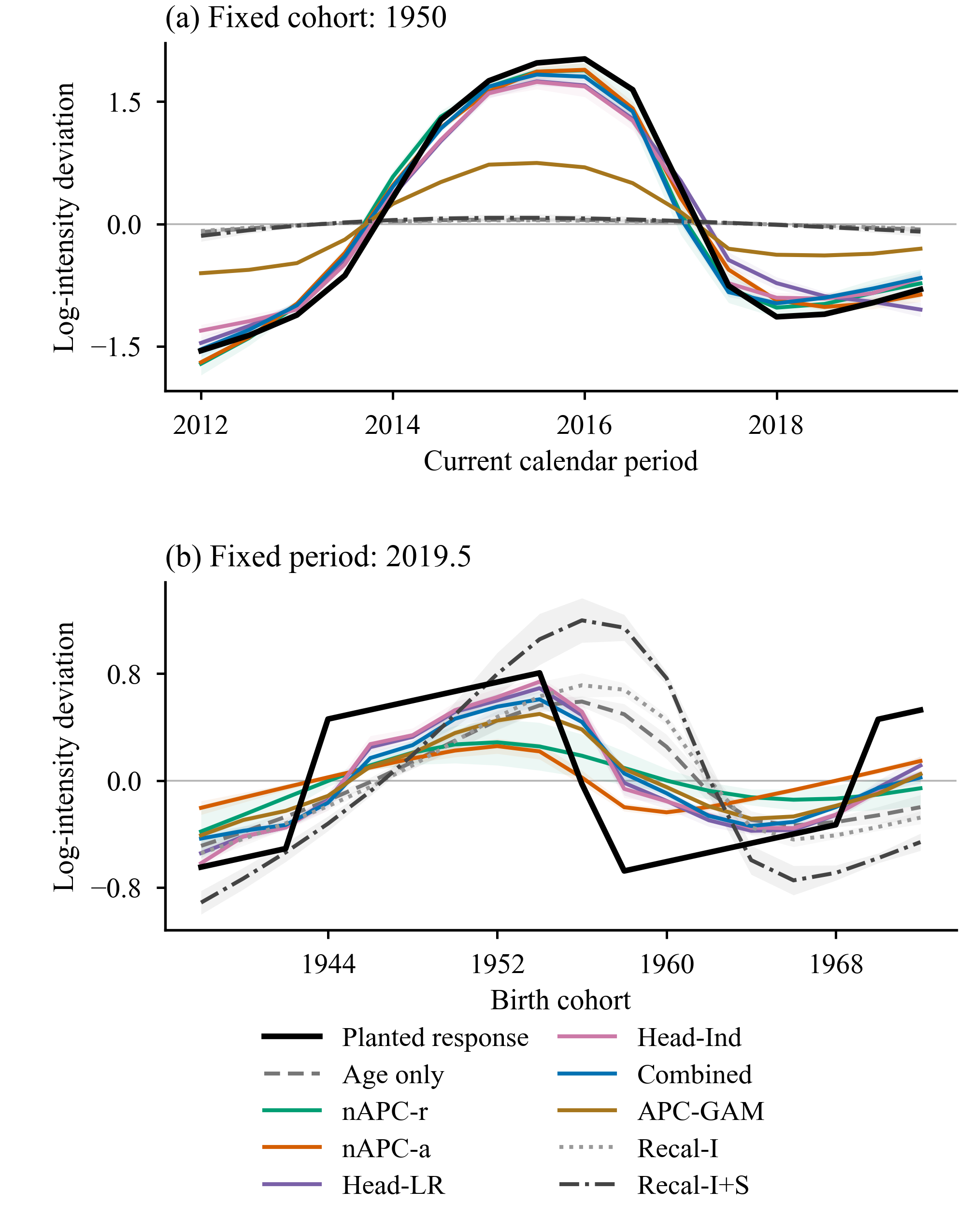}
\caption{Supported complete-model responses in Outcome-smooth. Every token of each standardized five-token probe obeys $a=p-c$. (a) Joint age/period advancement at cohort 1950; (b) joint age/cohort variation at period 2019.5. Lines show detrended log-intensity responses averaged across the three death transitions and five independent populations; bands show one sample population SD. The standardized historical token window moves with each query; this is not a locked-history forecast.}
\label{fig:same-patient-period-response}
\end{figure}

\section{Discussion}

Longitudinal records are temporally heterogeneous not only between
model development and deployment, but also within individual patient
histories. Our results support three main conclusions. First, absolute
calendar context can improve forecasting and calibration. Second, mechanism-aligned conditioning families perform differently depending on how temporal variation enters the data. Third, predictive improvement does not necessarily
imply faithful recovery of the underlying temporal structure. Calendar
context should therefore be treated as an explicit modelling choice,
rather than as a generic added covariate.

The simulations show that mechanism alignment is a hypothesis about
useful model structure, rather than a guarantee of forecasting
superiority. In these experiments, the strongest route depends
on the drift profile and metric, and lower contrast error need not imply
better probabilistic forecasts. Recent-window recalibration changes
current transition rates or rescales existing risk contrasts; it cannot
generally represent a history--period interaction. Candidate routes
should therefore be compared on held-out temporal prediction rather
than selected from their architectural labels.

The three neural routes encode corresponding assumptions. {\nAPCr}
allows the meaning of a recorded event to depend on its era of
observation. {\nAPCa} allows the contribution of prior history to depend
on both the historical and forecast periods. {\nAPCh} instead adds an
explicit current-time contribution to each transition intensity. These
routes are not interchangeable, and a combined model need not dominate
when the data are generated primarily by one mechanism. The combined model has the capacity to represent several mechanisms simultaneously, but at
the cost of greater capacity and weaker attribution.

Predictive performance and temporal recovery also measure different
properties. Prediction scores assess future state probabilities or
observed event sequences; recovery asks whether controlled model
responses reproduce planted temporal structure. Representation or
interaction conditioning may improve prediction without defining a
separable temporal curve. Conversely, an additive head may recover
contrasts while omitting interactions required for the best forecasts.
Neither objective substitutes for the other. Table~\ref{tab:synthetic-main}
reports complete-model contrast errors, while
Figures~\ref{fig:apc-output-functions} and~\ref{fig:same-patient-period-response}
show explicit components and supported complete-model responses.

Among the three routes, {\nAPCh} provides the clearest basis for direct
inspection. Its constraints resolve level and linear-trend aliasing
within the explicit APC head, with the two estimable linear directions
parameterised separately. They do not, however, uniquely allocate all
calendar-associated signal between that head and the flexible neural
history score. The imperfect recovery in
Figure~\ref{fig:apc-output-functions} illustrates this distinction:
the estimated curves are inspectable model components, not unique
causal or generative decompositions. Likewise, the shared components of
\texttt{\nAPCh-LR} are not individually identified;
interpretation should remain attached to the final
transition-specific curves.

Figure~\ref{fig:same-patient-period-response} complements these explicit
components with complete-model supported-history probes. The
longitudinal probe advances age and period at fixed cohort, shifting
the five-token history consistently. The cross-sectional probe fixes
current period and varies age and cohort together. Both preserve
$a=p-c$ at every token and compare identically detrended fitted and
reference responses. They measure joint temporal responses, not an
isolated period effect, a frozen-record forecast, or a causal contrast.

The main post-cutoff experiments also require a particular form of
extrapolation. The future date is known, but its association with risk
must be learned from variation observed before the cutoff. A genuinely
new shock beginning entirely after that cutoff cannot be inferred from
calendar coordinates alone. Moreover, the conditioning routes impose
different extrapolation behaviour: knot-based APC functions are held at
their boundary values, whereas continuous neural encodings and
attention terms are evaluated at future standardised coordinates.
Landmark occupancy forecasts hold observed history and clinical
covariates fixed, isolating calendar conditioning from uncertainty
about future measurements; they are not full simulations of subsequent
patient histories. This restriction does not apply to event NLL,
which conditions on observed post-cutoff history prefixes.

The multi-state formulation reveals differences that may be obscured
by terminal-outcome metrics. Models with similar mortality or dementia
risk can imply different intermediate pathways and transition-specific
calibration. Transition-level evaluation is therefore useful when the
clinical pathway, rather than only the final state, is of interest.

HRS and SHARE extend the evaluation to dated, temporally ordered
clinical transport, including assessments after the onset of COVID-19.
They provide evidence that calendar conditioning can improve forecasting
in these cohorts, without establishing that the pandemic caused the
observed gains. None of these analyses establishes a universally
preferred conditioning route or identifies the mechanism of drift from
the winning architecture.

Several limitations qualify these conclusions. The APC constraints
provide statistical, not causal, identification, and estimates may be
unstable in sparse Lexis regions. Because the routes use
location-specific parameterisations, we compare mechanism-aligned model
families rather than identical function classes or parameter budgets.
The simulations do not cover all forms of nonstationarity, and cohort
recovery is assessed only for the planted structures. The dated clinical evaluations do not identify the causal effect of a particular exogenous disruption, and a winning conditioning route is not a formal diagnosis of the drift mechanism.

As longitudinal records span more clinical eras, ignoring calendar
context may obscure meaningful temporal variation or make transient
system-level changes appear persistent. Our results do not support a
universally preferred architecture. When the mechanism is unknown,
compare Age-only, recent-window recalibration, GAM, and the calendar
routes using a later validation interval whose outcomes are completed
before deployment; choose by a prespecified forecasting metric such as
NLL, then commit the route before evaluating future outcomes. Domain
knowledge and curve inspection can guide the candidate set, but do not
replace temporal validation or formally identify the source of drift.
This selection procedure does not predict an entirely unseen future
shock.

\bibliography{aaai2027}

\end{document}